\documentclass[conference]{IEEEtran}
\IEEEoverridecommandlockouts
\usepackage{cite}
\usepackage{amsmath,amssymb,amsfonts}
\usepackage{algorithmic}
\usepackage{graphicx}
\usepackage{textcomp}
\usepackage{xcolor}
\usepackage{amssymb}
\usepackage{siunitx}
\usepackage{booktabs}
\usepackage{gensymb}
\usepackage{empheq}
\usepackage{pifont}
\usepackage[a4paper, total={184mm,239mm}]{geometry}
\def\BibTeX{{\rm B\kern-.05em{\sc i\kern-.025em b}\kern-.08em
    T\kern-.1667em\lower.7ex\hbox{E}\kern-.125emX}}

\newcommand{\xmark}{\ding{55}} 
\newcommand{\method}{\emph{MultiProjHD~}}
\newcommand{\methodB}{\emph{MultiProjHD}}

\begin{document}

\title{\emph{MultiProjHD}: Projection-Aligned Unsupervised HDC Ensembles for Efficient Edge Inference\\

\thanks{Funding agencies omitted for blind review}
}

\author{
Siddharth Sharma\textsuperscript{1}, Anya Wang\textsuperscript{1}, Tajana Rosing\textsuperscript{1} and Flavio Ponzina\textsuperscript{2}\\
\textsuperscript{1}UC San Diego, \textsuperscript{2}San Diego State University
}

\newcommand{\TODO}[1]{\textbf{\textcolor{red}{[TODO: #1]}}}

\maketitle 

\begin{abstract}

Embedded systems often need to learn from unlabeled data under tight resource constraints. Hyperdimensional computing (HDC) is attractive for this setting, but unsupervised HDC still suffers from limited clustering accuracy. Ensemble learning can improve robustness, yet unsupervised HDC ensembles are difficult to combine because independently trained clusters lack label-based correspondence and may reside in different projected hyperspaces. We propose \methodB, which combines bootstrap sampling and learner-specific random projections with projection alignment into a common HDC space, followed by intra- and inter-learner centroid consolidation. Across five datasets, \method improves clustering accuracy by up to 8\% over existing unsupervised HDC baselines while reducing the retained ensemble centroids by up to 7.7$\times$. The resulting model preserves single-model inference without retaining the complete ensemble during deployment.

\end{abstract}


\section{Introduction}

Embedded machine learning (ML) enables local data processing on resource-constrained platforms such as microcontrollers, single-board computers, and specialized processors, reducing latency, improving privacy, and limiting reliance on cloud communication~\cite{dini2024overview}. However, neural networks (NNs) can impose computational, memory, and energy demands that are difficult to sustain on constrained IoT or near-sensor devices~\cite{hosny2023internet, loker2023raspberry}, while hardware and software optimizations often trade accuracy for efficiency~\cite{cooper2021accuracy}. A further challenge arises when deployed systems continuously collect unlabeled data, making manual annotation and centralized retraining impractical. Unsupervised learning can support autonomous adaptation in this lifelong-learning setting, but improving learning quality while maintaining low runtime and memory overhead remains challenging~\cite{wang2024comprehensive}. Hyperdimensional computing (HDC) is a promising alternative for resource-constrained learning~\cite{kanerva2009hyperdimensional}. HDC relies on lightweight vector operations that expose substantial parallelism and can be efficiently accelerated in hardware~\cite{karunaratne2020memory}. These properties have motivated its use in personalized healthcare~\cite{ponzina2024glucosehd, gaddi2024hyperecg}, industrial IoT~\cite{gungor2023hd}, and smart transportation~\cite{chen2025hyperdimensional}. However, unsupervised HDC generally exhibits lower clustering accuracy than supervised HDC, particularly on complex tasks, limiting its applicability in autonomous and resource-constrained systems. Ensemble learning offers a potential solution by combining diverse learners to improve robustness and accuracy. HDC ensembles have already improved supervised classification~\cite{ponzina2024multi, enHDC}, but extending this idea to unsupervised HDC is non-trivial. In supervised ensembles, labels establish correspondence among class representations. Correspondence among independently generated clusters is also a known challenge in clustering ensembles and consensus clustering; in HDC, however, learner-specific randomized projections further complicate the problem because representations from different learners reside in distinct hyperspaces and cannot be directly compared or consolidated.

\method addresses this challenge by combining bootstrap sampling and learner-specific randomized projections to construct diverse HDC learners, approximately decoding their cluster representations into a projection-independent feature domain, and mapping them into a common HDC hyperspace. A two-stage consolidation procedure removes redundant representations within learners and aggregates consistent representations across learners. The final model retains a single shared projection and compact centroid set for inference, avoiding the need to preserve the full ensemble. Bagging and randomized projections provide complementary sources of diversity, while the key contribution of \method is enabling independently projected, unlabeled HDC representations to be aligned and consolidated into a compact inference model.
To the best of our knowledge, \method is the first HDC ensemble framework specifically designed for edge unsupervised learning. Our contributions are:
\begin{itemize}
    \item We introduce \methodB, an unsupervised HDC ensemble framework that addresses the lack of label-defined correspondence among independently learned cluster representations through projection alignment into a common HDC hyperspace.
    
    \item We propose a two-stage intra- and inter-learner consolidation procedure that removes redundancy introduced by overclustering and aggregates consistent representations across independently trained learners into a single-model inference representation.
    
    \item Across five datasets, \method improves clustering accuracy by up to 8\% over existing unsupervised HDC approaches, while post-training consolidation reduces the retained ensemble centroids, and corresponding centroid similarity comparisons at inference, by up to 7.7$\times$ relative to retaining the complete ensemble.
\end{itemize}
\section{Background and Related Work}

\subsection{Hyperdimensional Computing}

Hyperdimensional computing (HDC) is a brain-inspired computing paradigm that represents information using high-dimensional vectors and has been applied to a broad range of learning tasks~\cite{ponzina2024glucosehd, kim2018efficient, imani2018hdna}. HDC relies on simple vector operations that expose substantial parallelism and support efficient hardware acceleration~\cite{karunaratne2020memory}. Two fundamental operations are bundling ($\oplus$), which combines hypervectors, and binding ($\otimes$), which associates them~\cite{thomas2021theoretical}.

The HDC pipeline first encodes an input vector $\mathbf{x}\in\mathbb{R}^{m}$ into a hypervector $\mathbf{h}\in\mathbb{R}^{d}$, where $m$ is the original feature dimensionality and $d$ the HDC dimensionality. Common encoding schemes include random projection, ID-level, and $n$-gram-based encodings~\cite{thomas2021theoretical, karunaratne2020memory, kim2018efficient}. In supervised HDC, encoded samples belonging to the same class are bundled into class hypervectors~\cite{hernandez2021onlinehd}; inference then assigns a query to the most similar stored representation.

\subsection{Unsupervised HDC Learning}

Unsupervised HDC remains less explored than supervised HDC. Prior work often focuses on anomaly or threat detection using similarity thresholds~\cite{asgarinejad2024hdxpose, gungor2023hd, wang2022real}, while more recent approaches target autonomous and continual learning from unlabeled data~\cite{yu2024intelligence}. Without labels, HDC learning typically relies on clustering in the encoded space, using methods such as $k$-means~\cite{yun2023hyperdimensional, ge2024robust} or hierarchical clustering~\cite{fan2024specpcm}.

In~\cite{yun2023hyperdimensional}, $k$-means is combined with iterative quantization to improve robustness to device-level non-idealities, while in~\cite{ge2024robust}, similarity-based initialization and affinity propagation is explored to improve clustering quality at increased computational cost. Despite these advances, existing approaches mainly optimize a single HDC clustering model. In contrast, \method combines multiple independently trained learners, introducing the additional challenges of label-free cluster correspondence and incompatible learner-specific projection spaces. While the correspondence problem itself is not unique to HDC, learner-specific HDC projections introduce an additional representation alignment problem because independently learned centroids cannot be directly compared across hyperspaces.

\begin{figure*}[!t]
  \centering
  \includegraphics[width=\textwidth]{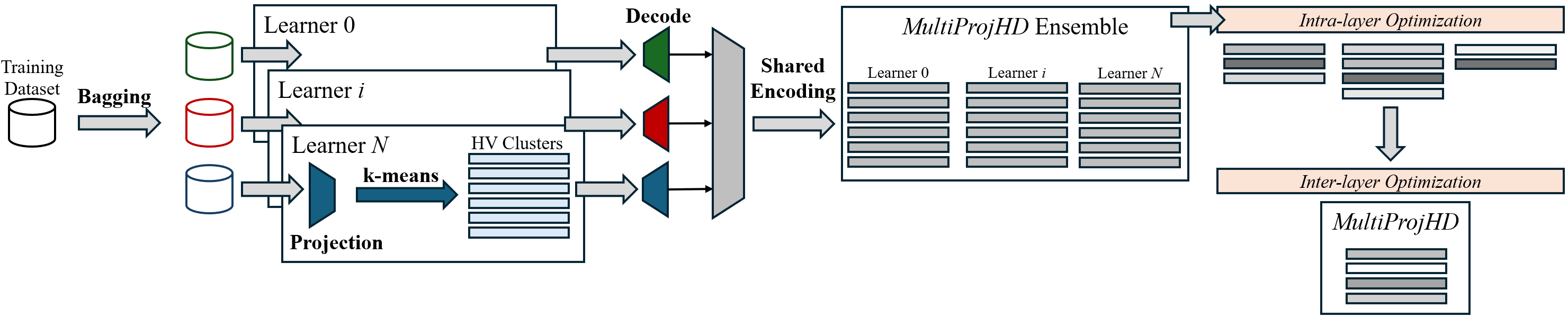}
  \caption{Overview of the \textit{MultiProjHD} framework. Bootstrap sampling and learner-specific randomized projections generate diverse HDC clustering models. Their cluster representations are decoded into a projection-independent feature space and mapped into a common HDC hyperspace, where intra- and inter-learner consolidation produce the final centroid set. Only the shared projection and consolidated centroids are retained for inference.}
  \label{fig:multiProjHD}
\end{figure*}

\subsection{Ensemble Learning}

Ensemble learning combines diverse base learners to improve predictive accuracy and robustness.
HDC ensembles have recently been explored in supervised settings. EnHDC~\cite{enHDC} combines classifiers with different dimensionalities, quantization levels, and encodings, while BagHD~\cite{ponzina2024multi} consolidates multiple HDC learners into a single inference model and BoostHD~\cite{jeong2025exploiting} introduces a boosting-based training strategy.
These methods rely on class labels to establish correspondence among representations generated by different learners. This assumption does not hold in unsupervised learning, where cluster indices carry no semantic identity. Moreover, independently projected learners operate in different hyperspaces and their centroids cannot be directly compared. 
The problem of combining independently generated clusterings has also been extensively studied under the terms \emph{cluster ensembles} and \emph{consensus clustering}. These methods establish agreement across clusterings using, for example, co-association matrices, graph or hypergraph representations, or explicit cluster matching~\cite{xanthopoulos2014review}. Unlike these approaches,
\method operates on HDC centroid representations produced using learner-specific random projections. Thus, before cross-learner consolidation can be performed, the representations themselves must
first be mapped into a comparable space.

\begin{table}[t]
\centering
\caption{Qualitative comparison of \method with representative HDC clustering and ensemble-learning approaches.}
\resizebox{\columnwidth}{!}{
\begin{tabular}{l|c|c|c|c}
\textbf{Work} & \textbf{Learning Setting} & \textbf{Ensemble} & \shortstack{\textbf{Cross-model}\\\textbf{correspondence}} & \shortstack{\textbf{Single-instance}\\\textbf{inference}} \\ \hline

HDCluster~\cite{imani2019hdcluster} & Unsupervised & \xmark & N/A & \checkmark \\

SB Kmeans~\cite{ge2024robust} & Unsupervised & \xmark & N/A & \checkmark \\

EnHDC~\cite{enHDC} & Supervised & \checkmark & Label-based & \xmark \\

BagHD~\cite{ponzina2024multi} & Supervised  & \checkmark & Label-based & \checkmark \\

BoostHD~\cite{jeong2025exploiting} & Supervised & \checkmark & Label-based & \xmark \\

\methodB & Unsupervised & \checkmark & Label-free + Alignment & \checkmark \\

\end{tabular}
}
\label{tab:comparison}
\vspace{-2em}
\end{table}
\section{\emph{MultiProjHD}: Projection-Diverse Unsupervised HDC Ensembles}

This section introduces \methodB, an unsupervised HDC ensemble framework that exploits diversity across independently trained learners while ultimately producing a consolidated single-model representation for inference. The key challenge addressed by \method is that independently trained unsupervised learners do not have label-defined cluster correspondence. Moreover, when different randomized projections are used, their cluster representations reside in different hyperspaces and cannot be directly compared or aggregated.
\method addresses these challenges in three stages. First, multiple HDC learners are independently trained using bootstrap sampling and learner-specific randomized projections. Second, their learned cluster representations are approximately mapped back into a projection-independent feature domain and subsequently re-encoded into a common HDC hyperspace. Finally, a two-stage intra- and inter-learner consolidation procedure removes redundant representations and aggregates consistent cluster structures across learners. The resulting model retains only a shared projection and a consolidated centroid set for inference. An overview of the complete framework is illustrated in Figure~\ref{fig:multiProjHD}.

\subsection{Constructing Diverse HDC Learners}

\method introduces ensemble diversity through two complementary mechanisms: bootstrap sampling of the training data and learner-specific randomized projections. Bootstrap sampling changes the observations available to each learner, whereas independent projections alter the geometry of the HDC space in which clustering is performed. The resulting learners therefore differ both in their training data and in their feature representations.
Let $X = \{\vec{x}_1,\ldots,\vec{x}_n\}, \qquad \vec{x}_j \in \mathbb{R}^{m}$
denote the unlabeled training dataset, where $m$ is the dimensionality of the original feature space. For each learner $i \in \{1,\ldots,N\}$, a bootstrapped training set $X^{(i)}$ is sampled from $X$ with replacement. Each learner independently generates a random projection matrix $P_i \in \mathbb{R}^{m \times d},$
where $d$ denotes the HDC dimensionality. The learner-specific HDC representation is then obtained as $
\vec{H}^{(i)} = X^{(i)}P_i,$ where the entries of $P_i$ are generated by sampling a Gaussian distribution. No normalization/quantization function is applied to this projection to reduce reconstruction noise in the following pseudo-inverse projection stage (see Section~III.B).

Each learner independently applies $k$-means clustering in its own projected HDC space and produces $k$ centroid hypervectors. We intentionally use an overclustered initial representation rather than requiring the initial number of centroids to match the final number of semantic clusters. This allows individual learners to capture finer-grained structures that can subsequently be consolidated. Importantly, the central contribution of \method is the mechanism that subsequently aligns and consolidates these independently learned and mutually incompatible cluster representations in the HDC domain.

\subsection{Projection Alignment in a Shared HDC Space}

Learner-specific projections improve ensemble diversity, but they also prevent direct comparison of the resulting centroids because each learner operates in a different HDC hyperspace. A centroid learned using $P_i$ cannot, in general, be compared directly with a centroid learned using $P_j$. \method therefore introduces an intermediate projection-alignment stage that maps independently learned centroids into a common representation space.
Consider the $j$-th centroid learned by learner $i$, $\vec{h}^{(i)}_j \in \mathbb{R}^{d}.$
We first obtain a projection-independent approximation of this centroid in the original $m$-dimensional feature domain using the Moore--Penrose pseudoinverse of the corresponding learner-specific projection matrix: $\tilde{\vec{c}}^{(i)}_j = \vec{h}^{(i)}_j P_i^{\dagger},$ where $P_i^{\dagger} \in \mathbb{R}^{d \times m}.$ For a full-row-rank projection matrix $P_i$, the pseudoinverse can be expressed as $ P_i^{\dagger} = P_i^{T} \left(P_iP_i^{T}\right)^{-1}.$ 
This transformation maps the learned centroid in the original feature domain, removing the learner-specific coordinate system and enabling subsequent alignment.

After decoding, a shared projection matrix $P_{\mathrm{shared}} \in \mathbb{R}^{m \times d}$
is generated once and applied uniformly to all decoded centroids: $\bar{\vec{h}}^{(i)}_j = \phi\left( \tilde{\vec{c}}^{(i)}_j P_{\mathrm{shared}} \right)$, where $\phi\left( \cdot \right)$ represents a binarization function. All centroid representations are therefore mapped into the same $d$-dimensional HDC hyperspace and can be consistently compared using simple Hamming similarity.

We intentionally perform clustering in the learner-specific HDC spaces before this alignment stage rather than applying $k$-means directly to the original input representation. First, the independent projected spaces provide representation-level diversity across ensemble members, which is a key component of the proposed method. Second, clustering in HDC space preserves compatibility with existing hardware-oriented HDC representations and accelerators~\cite{karunaratne2020memory}. Prior work has also demonstrated robustness of HDC-based clustering to hardware non-idealities~\cite{yun2023hyperdimensional}. 
An alternative design would perform centroid consolidation directly in the decoded feature domain and apply $P_{\mathrm{shared}}$ only after merging. In the present implementation, consolidation is instead performed after mapping all centroids into the shared HDC space so that both consolidation and inference operate under the same similarity representation. We do not experimentally compare these two alternatives in this work.

\subsection{Two-Stage Cluster Consolidation}

\begin{figure}[t]
  \centering
  \includegraphics[width=0.99\columnwidth]{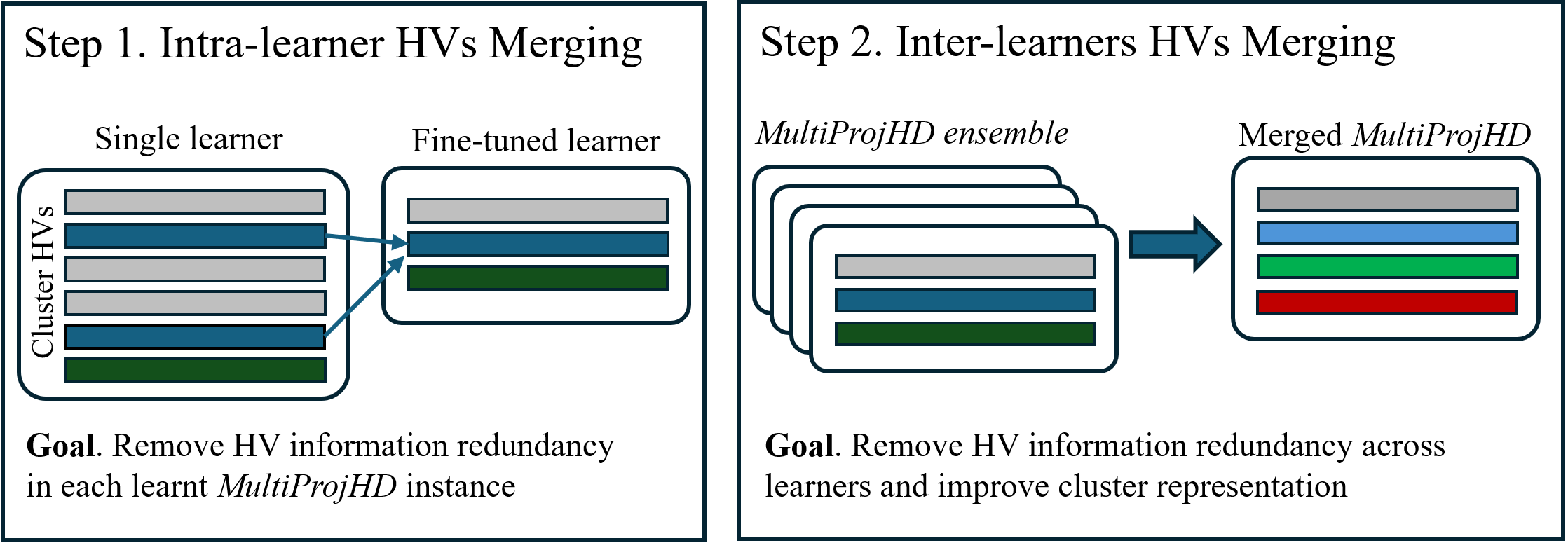}
  \caption{Two-stage centroid consolidation in \method. Intra-learner consolidation first removes redundant centroids generated by overclustering within each learner. Inter-learner consolidation then aggregates similar representations generated independently by different learners. The resulting centroid set forms the consolidated model used during inference.}
  \label{fig:optimization}
\end{figure}

Once all centroid representations have been mapped into the shared HDC hyperspace, \method applies a two-stage consolidation procedure. The two stages address different forms of redundancy. \emph{Intra-learner consolidation} removes redundant centroids introduced by intentional overclustering within an individual learner, whereas \emph{inter-learner consolidation} identifies similar representations that recur across independently trained learners.
We use this hierarchical decomposition to distinguish within-model redundancy from cross-model agreement. The present work does not claim that this decomposition is universally superior to a one-shot global consolidation strategy; rather, the two stages provide an explicit mechanism for separately addressing the two sources of redundancy created during ensemble construction.

\textbf{Intra-learner consolidation.}
Each learner initially produces $k$ centroids, with $k$ intentionally selected to provide an overclustered representation. After projection alignment, centroids belonging to the same learner are compared using cosine similarity. Two centroid representations are considered sufficiently similar for merging when
$\sigma\left(\bar{\vec{h}}^{(i)}_a, \bar{\vec{h}}^{(i)}_b\right) \geq \tau_{\mathrm{intra}},$
where $\tau_{\mathrm{intra}}$ denotes the intra-learner similarity threshold. Thresholds are selected using the validation partitions only and are kept fixed during test evaluation. Cluster labels are not used to select either threshold.
For each resulting group $\mathcal{G}_m$, its members are averaged to produce a consolidated centroid:
$\hat{\vec{c}}_m = \frac{1}{|\mathcal{G}_m|} \sum_{\vec{h} \in \mathcal{G}_m} \vec{h}.$
The resulting centroid is normalized again before being used in the subsequent inter-learner consolidation stage. This step reduces the redundancy introduced by overclustering while retaining multiple distinct cluster representations when their similarity is below the merging threshold.

\textbf{Inter-learner consolidation.}
The remaining centroids are then compared across different learners. This stage serves a different purpose from intra-learner merging: rather than correcting redundancy within a single clustering solution, it identifies recurring cluster structures produced independently by multiple ensemble members.

Centroids from different learners are considered compatible when
$\sigma\left(\hat{\vec{c}}_a, \hat{\vec{c}}_b\right) \geq \tau_{\mathrm{inter}},$
where $\tau_{\mathrm{inter}}$ is the inter-learner similarity threshold.
Centroids that do not satisfy the cross-learner matching criterion are removed from the consolidated representation. Operationally, this retains representations supported by multiple ensemble members while discarding cluster structures that appear only in individual learners. We do not assume that such unmatched representations necessarily correspond to outliers; rather, they simply lack sufficient agreement across the ensemble according to the chosen similarity criterion.
The final consolidated centroid set is
$\hat{C} = \left\{ \hat{\vec{c}}_1,\ldots, \hat{\vec{c}}_M \right\},$
where $M$ is the number of centroids remaining after consolidation. This set forms the single-model representation used during inference.
For a test sample $\vec{x}$, only the shared projection is required:
$\vec{x}_{\mathrm{proj}} = \phi\left( \vec{x}P_{\mathrm{shared}} \right).$
The sample is then assigned to the most similar consolidated centroid:
$\hat{y} = \arg\max_j \sigma\left( \vec{x}_{\mathrm{proj}}, \hat{\vec{c}}_j \right).$

Thus, the learner-specific projection matrices and intermediate centroid sets are required only during ensemble construction and consolidation. Deployment retains one shared projection and the final consolidated centroid set, avoiding the need to independently evaluate all $N$ ensemble members.

\subsection{Computational and Memory Complexity}

\method deliberately introduces additional computation and temporary storage during training because multiple independently projected learners must be constructed before consolidation. Its primary efficiency benefit therefore occurs after training, when the complete ensemble is converted into a compact inference representation. Before consolidation, an ensemble containing $N$ learners and $k$ centroids per learner requires $\mathcal{O}(Nkd)$ storage for the centroid representations. If all learner-specific projection matrices are simultaneously retained, their storage additionally scales as $\mathcal{O}(Nmd).$ A direct ensemble implementation would require each test sample to be processed using the learner-specific projection of every ensemble member and compared against each learner's centroid set. Ignoring constant factors, the corresponding inference complexity scales as $\mathcal{O}(Nmd + Nkd).$ After consolidation, \method retains only one shared projection and $M$ consolidated centroids. Its inference storage therefore scales as
$\mathcal{O}(md + Md),$ while the corresponding inference complexity becomes $\mathcal{O}(md + Md).$ Consequently, the deployed representation no longer scales directly with the number of ensemble members $N$. This reduction does not eliminate the additional resources required during model construction; rather, \method trades higher training-time computation and temporary storage for improved clustering quality while retaining single-model inference complexity after consolidation. The $Md$ term represents consolidated-centroid storage, whereas the $md$ term corresponds to the shared encoder. These two terms are reported separately in the experimental analysis because the projection representation depends on the implementation (e.g., explicitly stored matrix versus deterministic generation from a pseudorandom seed).
\section{Experimental Setup}

\textbf{Datasets.}
We evaluate \method on five widely used benchmark datasets: MNIST~\cite{deng2012mnist}, ISOLET~\cite{asuncion2007uci}, UCI-HAR~\cite{anguita2013public}, CIFAR-10~\cite{krizhevsky2009learning}, and CIFAR-100~\cite{krizhevsky2009learning}. For CIFAR-10 and CIFAR-100, we implement \method on top of the HDnn pipeline~\cite{dutta2022hdnn} with a lightweight ResNet8 backbone pretrained in a supervised manner on TinyImageNet (not CIFAR, to avoid label information leakage). 
Class labels are not used during clustering, learner alignment, or centroid consolidation; they are used only to evaluate the resulting cluster assignments.

\textbf{Baselines.}
We compare \method against HDCluster~\cite{imani2019hdcluster}, a representative single-instance unsupervised HDC clustering method, and SB Kmeans~\cite{ge2024robust}, a recent HDC-based clustering approach. Supervised HDC ensemble methods are considered separately when analyzing inference-time representation size and computational overhead and are clearly not included in the accuracy analysis, as their training procedures and predictive accuracy are not directly comparable with \method because they exploit labeled training data.

\textbf{Metrics.}
Clustering accuracy is evaluated following~\cite{imani2019hdcluster, ge2024robust}, and the average accuracy of ten runs is reported. 

Because cluster identifiers are permutation invariant, predicted clusters are mapped to ground-truth classes before computing accuracy. When the numbers of predicted clusters and classes permit a one-to-one assignment, we use the Hungarian algorithm~\cite{kuhn1955hungarian} to maximize the number of matched samples. When $M>C$, each predicted
cluster is instead associated with its majority ground-truth class, allowing multiple clusters to map to the same semantic class. Ground-truth labels are used only for this post-hoc evaluation. We additionally report training and inference runtime and the number of centroids retained after consolidation. The latter directly determines the number of centroid-similarity computations performed during HDC inference.

\textbf{Runtime Platform.}
Training runtime is measured using the Python implementation on an NVIDIA RTX™ 6000 GPU, whereas inference runtime is measured on the ARM Cortex-M4 platform, representative of embedded systems-class computing hardware. Inference-storage values are analytically computed from the retained representation size. Unless otherwise stated, runtime values and storage estimates therefore correspond to different evaluation environments and are reported only for their respective training- or inference-side comparisons. 

\textbf{\method Implementation.}
We implement \method and the considered unsupervised baselines in Python. Unless otherwise specified, the HDC dimensionality is fixed at $d=10{,}000$ and \method is designed using 2--5 learners. \method does not require the initial number of clusters to equal the final number of semantic clusters. In our experiments, we set $k=2C$, where $C$ is the known number of benchmark classes, to provide a consistent degree of overclustering across datasets. Class labels are not used during clustering, alignment, or consolidation. Thus, our current evaluation does not address automatic estimation of the unknown number of classes.
For accuracy comparisons, the number of clusters used by the single-instance baselines is set equal to the final number of centroids retained by \methodB, providing comparable inference representation sizes. A summary of each benchmark-specific experimental configuration is provided in Table~II.

\begin{table}[t]
\centering
\caption{Dataset-specific \method best configurations and centroid counts.}
\begin{tabular}{lrrrrrrr}
\hline
Dataset & $C$ & $k$ & $N$ & $\tau_{\mathrm{intra}}$ & $\tau_{\mathrm{inter}}$ & $Nk$ & $M$\\
\hline
MNIST     & 10  & 20 & 5 & 0.90 & 0.95 & 100 & 20 \\
ISOLET    & 26  & 52 & 4 & 0.90 & 0.95 & 208 & 27\\
UCI-HAR   & 6   & 12 & 3 & 0.95 & 0.90 & 36 & 8\\
CIFAR-10  & 10  & 20 & 5 & 0.95 & 0.97 & 100 & 15 \\
CIFAR-100 & 100 & 200 & 5 & 0.95 & 0.97 & 1,000 & 150\\
\hline
\end{tabular}
\end{table}


\begin{figure}[t]
    \centering
    \includegraphics[width=0.95\columnwidth]{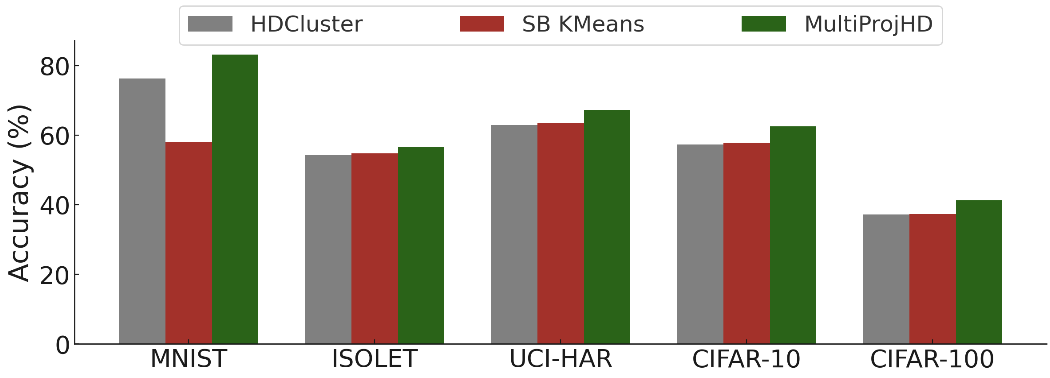}
    \caption{Clustering accuracy of \method compared with the single-instance unsupervised HDC baselines HDCluster~\cite{imani2019hdcluster} and SB Kmeans~\cite{ge2024robust} across five datasets.}
    \label{fig:accuracy_results}
\end{figure}

\begin{figure*}[!t]
  \centering
  \includegraphics[width=\textwidth, height=0.15\textheight]{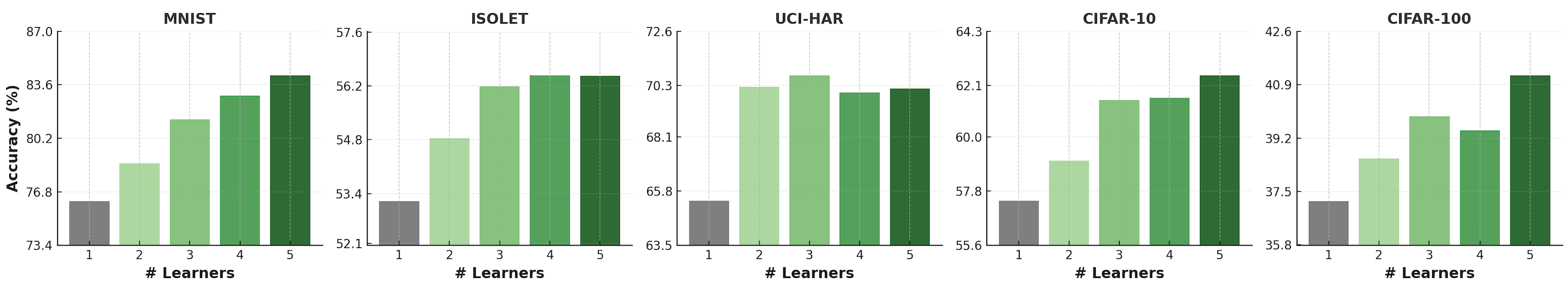}
  \caption{Clustering accuracy of \method for different ensemble sizes. The single-instance baseline (gray bar) corresponds to our implementation of HDCluster~\cite{imani2019hdcluster}.}
  \label{fig:accuracy_learners}
\end{figure*}

\section{Experimental Results}

\subsection{Accuracy Analysis}

Figure~\ref{fig:accuracy_results} compares the clustering accuracy of \method with HDCluster~\cite{imani2019hdcluster} and SB Kmeans~\cite{ge2024robust} across five datasets. Using five learners, \method improves over HDCluster by an average of 4.9\% and over SB Kmeans by approximately 6\%. These comparisons consider methods operating under the same unlabeled-training assumption. On CIFAR-10 and CIFAR-100, \method achieves gains of approximately 4--5\%, indicating that the proposed alignment and consolidation mechanism remains effective on the higher-dimensional representations generated through the HDnn pipeline.

Figure~\ref{fig:accuracy_learners} evaluates the effect of ensemble size. On MNIST, accuracy improves when moving from one to two learners and continues to increase up to five learners. The relationship is nevertheless dataset dependent: ISOLET and UCI-HAR achieve their highest average accuracy with four and three learners, respectively, although the differences among larger ensembles are small and may reflect run-to-run variability. To isolate projection diversity, we also compare against unsupervised bagging with a shared projection. Bagging alone provides approximately 1--2\% improvement over a single learner, while learner-specific randomized projections provide a further 1--3\% gain.

\begin{figure}[t]
    \centering
    \includegraphics[width=0.95\columnwidth]{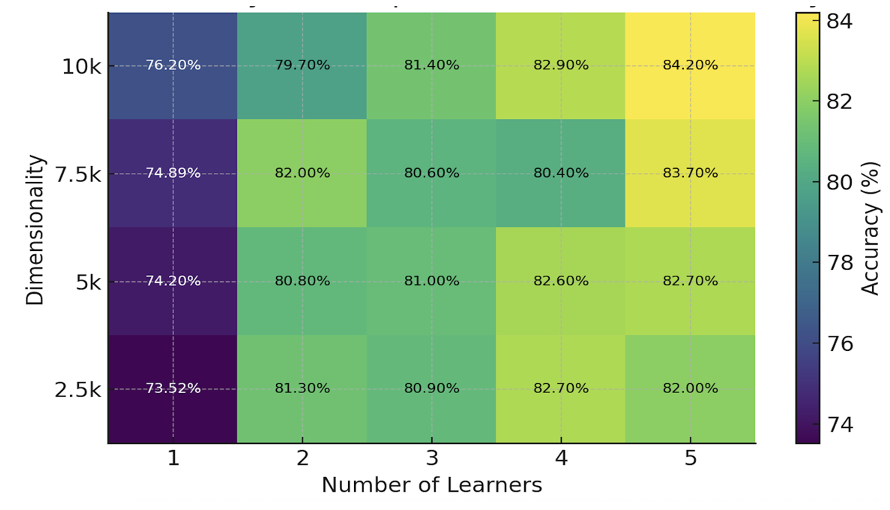}
    \caption{Clustering accuracy of \method on MNIST for different HDC dimensionalities and ensemble sizes.}
    \label{fig:dim-learners}
\end{figure}

Finally, Figure~\ref{fig:dim-learners} jointly evaluates HDC dimensionality and ensemble size on MNIST. Both parameters affect clustering accuracy, but ensemble size has the larger impact within the explored configurations, with improvements up to 9\%. In particular, two learners at $d=5{,}000$ outperform a single learner at $d=10{,}000$, showing that ensemble diversity can partially compensate for reduced dimensionality. This provides a useful trade-off between per-learner representation size and ensemble size, while \method consolidation avoids retaining the full multi-learner representation during inference.

\subsection{Training and Inference Overhead}

\method introduces additional training cost because multiple independently projected learners must be constructed before consolidation. Its objective is therefore not to minimize training-time resources, but to exploit ensemble diversity during model construction while avoiding the cost of retaining and evaluating the full ensemble at inference.

Table~\ref{tab:train_infer_cost} reports training runtime, inference runtime, and inference-time model storage. HDCluster~\cite{imani2019hdcluster} and SB Kmeans~\cite{ge2024robust} are directly comparable unsupervised baselines. EnHDC~\cite{enHDC}, BoostHD~\cite{jeong2025exploiting}, and BagHD~\cite{ponzina2024multi} are supervised HDC ensembles included only to contextualize the inference overhead of retaining multiple learners.

Relative to HDCluster, the five-learner \method configuration increases training runtime from 1.9\,s to 4.08\,s, corresponding to a $2.12\times$ overhead due to constructing, clustering, aligning, and consolidating multiple learners. This runtime should not be interpreted as intrinsic sub-linear scaling; however, the learners are independent and can be trained in parallel when sufficient resources are available. At inference, the learner-specific projections and centroid sets are discarded, leaving only the shared projection and consolidated centroid set. \method therefore has the same structural inference form as a single HDC model, avoiding per-learner projection and similarity search. In the evaluated configuration, this results in the same inference runtime and model storage as HDCluster.

The supervised ensemble methods in Table~\ref{tab:train_infer_cost} illustrate the overhead of retaining multiple learner representations at inference. Compared with these multi-model implementations, the consolidated \method model requires up to $20\times$ less inference storage in the considered configurations. This comparison concerns inference representation size only and does not imply comparable training efficiency or predictive accuracy across supervised and unsupervised methods.

\begin{table}[t]
\caption{Training runtime, inference runtime, and centroid storage. Supervised HDC ensembles are included only to contextualize inference-time ensemble overhead; their training procedures and accuracy are not directly comparable with \methodB.}
\label{tab:train_infer_cost}
\centering
\begin{tabular}{lccc}
\hline
\textbf{Method} & \textbf{Train [s]} & \textbf{Inference [ms]} & \textbf{Storage [KB]} \\ \hline
HDCluster~\cite{imani2019hdcluster}
& 1.9 (1$\times$)
& 149.8 (1$\times$)
& 195.3 (1$\times$) \\

SB Kmeans~\cite{ge2024robust}
& 2.1 (1.09$\times$)
& 149.8 (1$\times$)
& 195.3 (1$\times$) \\

EnHDC~\cite{enHDC}
& N/A
& 419.4 (2.8$\times$)
& 3,906.2 (20$\times$) \\

BoostHD~\cite{jeong2025exploiting}
& N/A
& 239.7 (1.6$\times$)
& 976.5 (5$\times$) \\

BagHD~\cite{ponzina2024multi}
& N/A
& 149.8 (1$\times$)
& 234.4 (1.2$\times$) \\

\method
& 4.08 (2.12$\times$)
& 149.8 (1$\times$)
& 195.3 (1$\times$) \\ \hline
\end{tabular}
\end{table}

\subsection{Centroid Consolidation and Deployment Implications}

The final number of retained centroids provides a direct measure of the effectiveness of the intra- and inter-learner consolidation stages. Compression is here defined as $\frac{Nk}{M}$ and represents the overall reduction of initially generated HDC centroids from the initial ensemble deployment. On MNIST, five learners initially generate a total of 100 centroids, while the proposed consolidation procedure reduces the representation to 20 centroids, corresponding to a $5\times$ reduction relative to retaining the complete ensemble.
On ISOLET, the considered four-learner representation is reduced to 27 centroids, compared with 26 semantic classes in the benchmark, corresponding to a $7.7\times$ reduction. For UCI-HAR, \method produces 8 final centroids for 6 benchmark classes. On CIFAR-10 and CIFAR-100, the final representations contain 15 and 150 centroids, respectively, corresponding to approximately $6.7\times$ compression in both cases.

These results show that intra- and inter-learner consolidation removes a substantial fraction of the redundancy introduced by intentional overclustering and ensemble construction. Importantly, the final centroid count is not constrained to equal the number of ground-truth classes. Instead, it represents the number of recurring cluster structures retained by the unsupervised consolidation procedure.
Centroid reduction directly affects inference complexity. HDC inference compares the encoded query against every stored centroid; therefore, reducing the centroid count from $Nk$ before consolidation to $M$ after consolidation reduces the number of centroid-similarity computations by the same factor. A reduction in similarity operations directly decreases the number of operations required during inference. Because learner-specific projections and centroid sets are discarded after consolidation, \method similarly avoids the per-learner projection and similarity-search overhead that would otherwise be required by a direct ensemble implementation.




\section{Conclusion}

In this work, we presented \method, an unsupervised HDC ensemble framework that aligns independently projected cluster representations into a common HDC space and consolidates them through intra- and inter-learner merging.
Across five datasets, \method improves clustering accuracy by up to 8 percentage points over existing unsupervised HDC baselines. After training, the ensemble is reduced to a single shared projection and consolidated centroid set, decreasing the number of retained centroids and corresponding similarity computations by up to $7.7\times$. Compared with prior HDC ensembles that retain multiple learner representations at inference, \method reduces inference-model storage by up to $20\times$.
These results show that ensemble diversity can improve unsupervised HDC accuracy without preserving full ensemble complexity during deployment. Future work will investigate direct power measurements and hardware-specific validation.

\section{Acknowledgments}
This work was supported in part by PRISM and CoCoSys, centers in JUMP 2.0, an SRC program sponsored by DARPA,  DOE/SC DeCoDe  \#84245 led by PNNL, part of MEERCAT, and NSF grant \#2112665, \#2211386, \#2052809, and \#2112167.

\bibliographystyle{IEEEtran}
\bibliography{reference}

\end{document}